\documentclass[journal]{IEEEtran}

\usepackage{iftex}
\ifXeTeX

\fi

\usepackage{amsmath}
\usepackage{booktabs}
\usepackage{graphicx}
\usepackage{makecell}
\usepackage{microtype}
\usepackage{subcaption}
\usepackage{acro}
\usepackage{stfloats}
\usepackage[hidelinks]{hyperref}
\usepackage[capitalize,noabbrev]{cleveref}

\title{GXSplat: High performance GPU accelerated 3DGS-based X-ray imaging}

\author{Utkarsh~Verma,
  Klaus~J.~Engel,
  H.~Peter~Hofstee,
  and~Zaid~Al-Ars%
\thanks{U. Verma and K.J. Engel are with Philips Innovation Engineering, Netherlands. H.P. Hofstee is with TUDelft, Netherlands. Z. Al-Ars is with HDL TypeTech, Netherlands.}}

\def\code#1{\texttt{#1}}

\DeclareAcronym{fps}{
  short = FPS,
  long = frames per second
}
\DeclareAcronym{cnn}{
  short = CNN,
  long = convolutional neural network
}
\DeclareAcronym{3dgs}{
  short = 3DGS,
  long = three-dimensional Gaussian splatting
}
\DeclareAcronym{cbct}{
  short = CBCT,
  long = cone-beam computed tomography
}
\DeclareAcronym{nvs}{
  short = NVS,
  long = novel view synthesis
}
\DeclareAcronym{ct}{
  short = CT,
  long = computed tomography
}
\DeclareAcronym{psnr}{
  short = PSNR,
  long = peak signal-to-noise ratio
}
\DeclareAcronym{lpips}{
  short = LPIPS,
  long = learned perceptual image patch similarity
}
\DeclareAcronym{ssim}{
  short = SSIM,
  long = structural similarity
}

\begin{document}

\maketitle

\begin{abstract}
  In this paper we present GXSplat, a system-level restructuring of the R$^2$-Gaussian forward pass for hardware-accelerated X-ray \ac{cbct}. Recent adaptations of \ac{3dgs} to \ac{ct}, including X-Gaussian, R$^2$-Gaussian, Volumetric 3DGS, and X-Field, prioritise reconstruction fidelity and differentiability. They inherit the rasterisation structure of RGB \ac{3dgs} without reconsidering its suitability for transmissive physics. GXSplat, on the other hand, focuses on forward projection performance. By analysing the \ac{3dgs} rasterisation pipeline for order-independent X-ray attenuation, we identify three optimisations for the R\(^2\)-Gaussian CUDA implementation: coalesced Gaussian–tile key generation, removal of depth sorting, and improved Gaussian-tile intersection culling. We implement the culling using AccuTile. These changes follow the principles of memory coalescing and workload reduction while preserving the Gaussian attenuation model, and are applicable to other 3DGS-based X-ray renderers.

  The first two optimisations are lossless with respect to the R$^2$-Gaussian forward renderer and together yield about 1.6$\times$ speedup, while AccuTile culling achieves a 3-4.5$\times$ over the same baseline, with forward-pass \ac{psnr} falling to 68.7\,dB on Chest and 70.9\,dB on BrainWeb. These changes move Gaussian-based \ac{cbct} projection toward real-time performance on commodity GPUs.
\end{abstract}


\section{Introduction}

\IEEEPARstart{X}{-ray} \ac{nvs} aims to generate projections of an object from previously unseen viewpoints using only a limited set of acquired X-ray images. Due to their strong penetration capability, X-rays reveal the internal anatomical structure and are indispensable in medical imaging and \ac{cbct} \cite{mobilenerf, x_ray_1, cbct_3, x_ray_3, iterative_1, sam_xray_25}. However, ionising radiation poses health risks, particularly at higher doses. Improving \ac{nvs} methods can therefore help reduce radiation exposure by enabling sparse acquisition while still providing comprehensive multi-view information for clinical assessment and downstream tasks such as sparse-view \ac{ct} reconstruction.

Beyond dose reduction, X-ray NVS techniques are also central to synthetic data generation and virtual imaging systems, including interventional training simulators, pre-procedural planning tools, AI dataset creation, system design and protocol optimisation, and medical education. Consequently, efficient and accurate X-ray NVS remains an important and actively studied problem, especially in circular cone-beam acquisition settings \cite{mv_x_1, mv_x_2, mv_x_3, iterative_2, vw_art, cbct, analytical_2, iterative_3}.

The primary objective of this work is to enable real-time X-ray image synthesis for interactive applications~\cite{sam_xray_26} and to reduce the cost of forward projection inside iterative and differentiable training pipelines. In these settings, forward projection speed becomes a dominant constraint. Gaussian mixture models emerged as a promising representation due to their analytic projectability and compatibility with modern GPU pipelines. Motivated by their rendering efficiency and continuous formulation, we analysed existing public X-ray Gaussian frameworks and focused on accelerating their forward projector to achieve real-time performance.

Recent advances in this direction are largely built upon \acf{3dgs} \cite{kerbl3Dgaussians}, which has been adapted from RGB rendering to X-ray \ac{cbct} as a continuous alternative to voxel-based forward projectors. Methods such as Radiative Gaussian Splatting (X-Gaussian) \cite{cai2024radiativegaussiansplattingefficient}, R$^2$-Gaussian \cite{r2gaus}, volumetric \ac{3dgs} (Vol3DGS) \cite{Talegaonkar2024Volumetrically}, and X-Field \cite{wang2025xfieldphysicallygroundedrepresentation} represent attenuation volumes as mixtures of anisotropic 3D Gaussians, enabling analytic projection and differentiable reconstruction. While these approaches demonstrate strong reconstruction fidelity, they largely retain the high-level rasterisation structure of RGB \ac{3dgs}.

In interactive and iterative settings, however, projection throughput rather than representational accuracy becomes the limiting factor. Achieving real-time performance, approximately 60 \ac{fps}, shifts attention toward GPU execution efficiency. Existing X-ray Gaussian pipelines typically inherit order-dependent scheduling components from optical rendering, despite X-ray attenuation being order-independent. Consequently, avoidable work and memory overhead persist.

This work revisits the X-ray \ac{3dgs} rasteriser from an algorithmic and GPU-architectural perspective. We do not propose a new scene representation. The system is called GXSplat because it uses Gaussian splats for X-ray forward projection. The implementation is available at \url{https://github.com/UtkarshVerma/GXSplat}. It is a system-level restructuring of the existing forward pass, preserving the R$^2$-Gaussian attenuation model while removing unnecessary ordering constraints, improving memory access patterns, and reducing redundant spatial processing. The resulting implementation substantially increases throughput, bringing real-time X-ray Gaussian rendering closer to practical deployment on commodity GPUs.

The main contributions of this work are as follows:

\begin{enumerate}
  \item \textbf{Depth-sort elimination for transmission rendering.}
    Exploiting commutativity of Gaussian accumulation removes depth keys, reducing memory traffic and sorting overhead for \textit{any order-independent Gaussian-based renderer}.

  \item \textbf{Coalesced \code{duplicateWithKeys} scheduling.}
    Reorganising per-Gaussian key–value expansion into a per-Gaussian–tile mapping enforces fully coalesced global memory writes, \textit{directly applicable to all 3DGS pipelines}.

  \item \textbf{AccuTile-based tighter tile intersections.}
    Integrating projected-ellipse culling from AccuTile into the X-ray pipeline reduces spurious tile activations and accelerates \code{render}; it is an optional speed-accuracy tradeoff, not a new culling algorithm.
\end{enumerate}

When integrated into R$^2$-Gaussian, the proposed optimisations deliver a 3-4.5$\times$ acceleration of the X-ray forward pass. Agreement with the baseline renderer is quantified using \ac{psnr} \cite{psnr}, \ac{ssim} \cite{Wang2004}, and \ac{lpips} \cite{zhang2018unreasonableeffectivenessdeepfeatures} (see \cref{sec:experiments}). Beyond this implementation, the modifications target structural properties of the preprocess $\rightarrow$ expansion $\rightarrow$ sort $\rightarrow$ render pipeline and are therefore directly transferable to other 3DGS-based X-ray renderers.

\begin{figure*}
  \centering
  \includegraphics[width=0.7\linewidth]{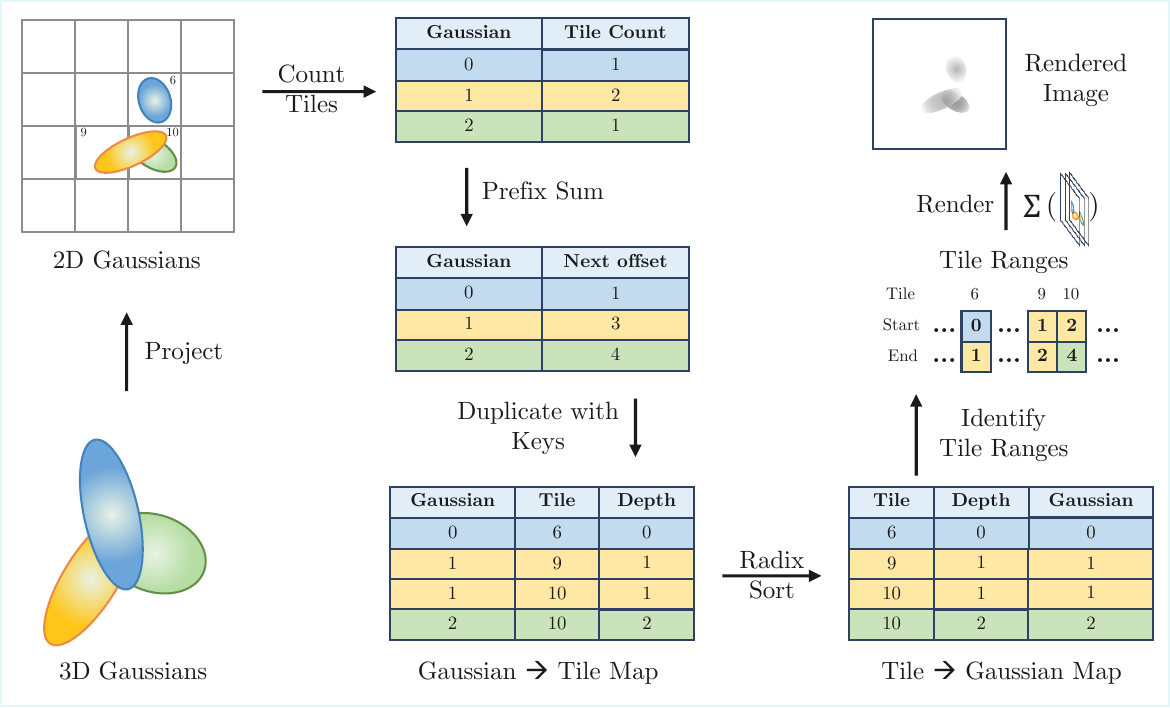}
  \caption{An overview of the X-ray 3DGS rasterisation pipeline for a trivial case of three Gaussians. The rendered image is broken down into a 4$\times$4 grid of tiles indexed in row-major order. Each table entry is colour coded to match the corresponding Gaussian.}
  \label{fig:pipeline-overview}
\end{figure*}

\section{Related Work}
\subsection{3D Gaussian Splatting (3DGS)}

\Acl{3dgs} \cite{kerbl3Dgaussians} represents scenes as mixtures of anisotropic 3D Gaussians and enables real-time differentiable rendering through GPU-based rasterisation. Subsequent work has focused primarily on improving rendering quality, stability, and efficiency in the RGB domain.

Variants such as FlashGS \cite{feng2024flashgsefficient3dgaussian} introduce optimisations including improved culling, level-of-detail strategies, and shader-level acceleration; coalescing there is largely warp-centric and targets RGB alpha compositing. Our \code{duplicateWithKeys} reformulation instead assigns one thread per Gaussian-tile pair, which keeps stores coalesced when many warps have sparse active threads, as with small X-ray footprints. Depth-sort removal applies only to order-independent X-ray accumulation and is not comparable to RGB compositing optimisations. Other RGB extensions refine anisotropic covariance parameterisations, regularisation strategies, and training dynamics.

\subsection{X-ray Gaussian Rendering}

X-ray Gaussian approaches adapt 3DGS to model attenuation fields instead of surface reflectance. X-Gaussian \cite{cai2024radiativegaussiansplattingefficient} introduced the first Gaussian-based forward projector for CBCT reconstruction. R$^2$-Gaussian \cite{r2gaus} refined the attenuation parameterisation and reconstruction fidelity, while X-Field \cite{wang2025xfieldphysicallygroundedrepresentation} further improved geometric modelling and physical grounding.

These works focus primarily on reconstruction accuracy and representation design. Computational aspects of the forward projector are largely inherited from the original 3DGS framework, and systematic GPU-level restructuring of the projection pipeline has not been the central focus.

Parallel work on volumetrically consistent Gaussian rasterisation \cite{Talegaonkar2024Volumetrically} studies analytic integration schemes aligned with physical transport, but does not investigate GPU scheduling efficiency or tile-activation overhead.

\subsection{GPU Scheduling and Tile-based Optimisation}

High-performance GPU pipelines commonly leverage prefix-sum compaction, hierarchical binning, and warp-aware task distribution to maximise memory coalescing and minimise divergence \cite{timfsst, MichielBrain, hasan2011dopa, ahmed2019gasal2}. In the RGB splatting literature, techniques such as AccuTile \cite{hanson2025speedysplatfast3dgaussian} improve Gaussian–tile intersection accuracy to reduce unnecessary computation.

However, no prior work systematically re-examines the full forward projection pipeline of X-ray Gaussian renderers from a GPU execution perspective. In particular, the interaction between key–value expansion, sorting, and tile activation remains underexplored in the transmissive rendering regime.

\begin{figure*}[t]
  \centering
  \includegraphics[width=0.75\linewidth]{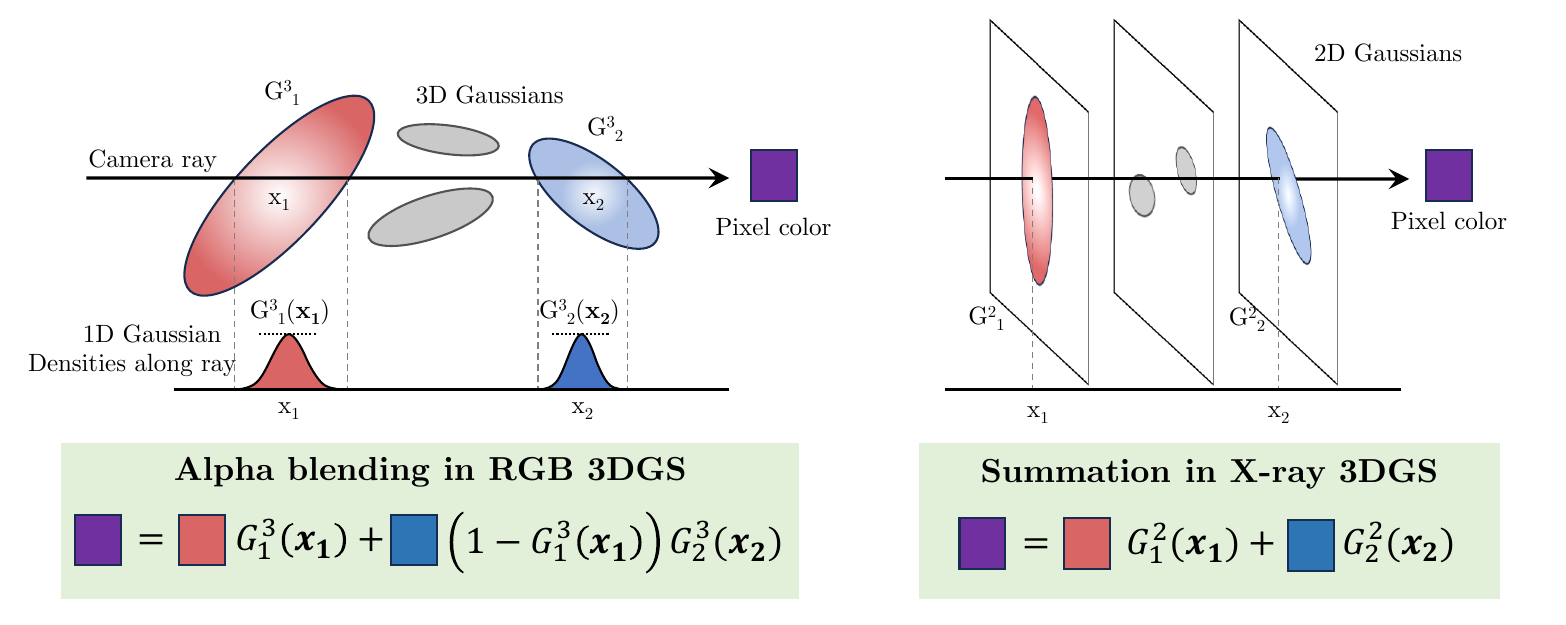}
  \caption{Comparison of Gaussian accumulation in RGB (left) and X-ray 3DGS (right). 3D and 2D Gaussians are denoted by $G^3(x)$ and $G^2(x)$, respectively. RGB 3DGS relies on order-dependent alpha blending, whereas X-ray 3DGS sums the projected 2D Gaussians, computing the pixel value directly from the accumulated attenuation. In X-ray 3DGS, the colour denotes the opacity or density of the Gaussian. Inspired from Vol3DGS \cite{Talegaonkar2024Volumetrically}.}
  \label{fig:depsort}
\end{figure*}

\section{Methods}
\subsection{Background}

We first summarise the forward projection pipeline used in existing Gaussian splatting implementations, including RGB 3DGS and X-ray derivatives such as R$^2$-Gaussian.

As illustrated in \cref{fig:pipeline-overview}, the rasterisation pipeline comprises seven main stages:

\begin{enumerate}
  \item \textbf{Project.} Each 3D Gaussian is transformed into camera space and projected onto the detector plane, yielding a corresponding 2D Gaussian footprint in screen space.

  \item \textbf{Count tiles.} For each projected Gaussian, the set of intersected screen-space tiles is determined, and the number of touched tiles is recorded in an array.

  \item \textbf{Prefix sum.} An exclusive prefix sum is computed over the tile counts to obtain write offsets for subsequent memory allocation of Gaussian–tile pairs.

  \item \textbf{Duplicate with keys.} Using the computed offsets, Gaussian–tile pairs are emitted into a global buffer. Each entry stores the tile identifier together with the Gaussian index and its depth along the X-ray direction.

  \item \textbf{Radix sort.} The buffer is sorted by a composite key of the form $(\text{Tile} \ll 32 | \text{Depth})$, grouping entries by tile and ordering them by depth. This effectively converts the Gaussian $\rightarrow$ Tile mapping into a Tile $\rightarrow$ Gaussian mapping.

  \item \textbf{Identify tile ranges.} Each tile's mapping range, that is start and end indices, in the Tile $\rightarrow$ Gaussian mapping are cached into an array of \code{(uint32, uint32)} values, indexed by the tile ID.

  \item \textbf{Render.} Each tile is processed in parallel on the GPU. Using the sorted Tile $\rightarrow$ Gaussian mapping and the ranges, all contributing 2D Gaussians are accumulated to produce the final detector image.
\end{enumerate}

Although this is how the algorithm is structured, the CUDA implementation has one slight deviation, and that is, it fuses stages 1 and 2 into a single CUDA kernel called \code{preprocess}. Apart from that, the other stages each have their corresponding CUDA kernels.

\subsection{Optimisations}\label{ssec:optimisations}

By analysing the original rasterisation pipeline, we identified three key bottlenecks and introduce targeted optimisations to address them in the following sections.

\subsubsection{Depth-sort Removal}

\begin{figure*}
  \centering
  \includegraphics[width=0.9\linewidth]{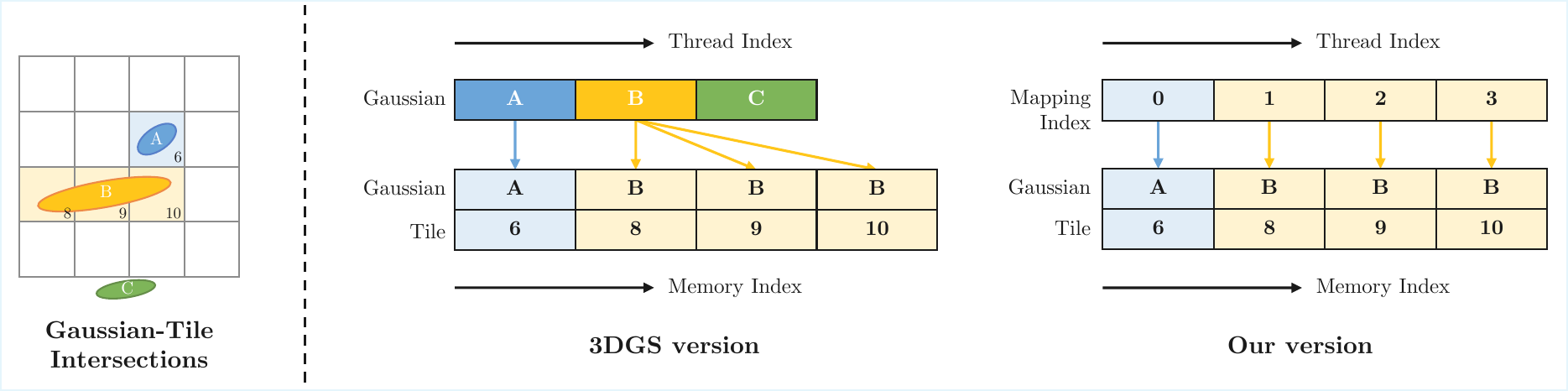}
  \caption{Comparison of memory access patterns in \code{duplicateWithKeys} for three Gaussians, showing original 3DGS versus our optimised version. Tile indices are annotated on the left.}
  \label{fig:dupkeys}
  \vspace{-0.5cm}
\end{figure*}

As shown in \cref{fig:depsort}, RGB and X-ray \ac{3dgs} differ fundamentally in how Gaussian contributions are accumulated. In RGB \ac{3dgs}, Gaussians are alpha-blended, making accumulation order-dependent. This is why the Gaussian–tile map stores depth information (see \cref{fig:pipeline-overview}) to ensure correct per-tile compositing.

By contrast, X-ray \ac{3dgs} sums projected 2D Gaussians, an operation that is commutative. Depth information is therefore unnecessary and can be removed. This reduces the Gaussian–tile map entries from \code{uint64} to \code{uint32}, lowering memory traffic and substantially speeding up the \code{RadixSort} stage (see \cref{sec:results}).

Because it relies only on commutativity, this optimisation generalises to any Gaussian-based renderer with order-independent accumulation.

\subsubsection{Coalesced \code{duplicateWithKeys} Scheduling}

In the original 3DGS implementation and R$^2$-Gaussian pipelines, the \code{duplicateWithKeys} kernel assigns one thread per Gaussian and writes multiple tile entries to global memory. This one-to-many pattern produces uncoalesced memory accesses and limits GPU throughput.

As shown in \cref{fig:dupkeys}, our optimisation distributes work across a \textbf{per Gaussian–tile mapping}, so that each thread writes a single Gaussian–tile pair, achieving \textbf{fully coalesced global memory writes}. This requires translating thread indices to Gaussian indices, which is done via a binary search over the prefix-summed tile counts. While this increases load traffic, coalesced stores dominate and reduce kernel runtime (see \cref{sec:results}). The approach is generally applicable to all 3DGS-derived pipelines, even outside the X-ray imaging context.

\subsubsection{Tighter Gaussian-tile Intersections}

\begin{figure}[b]
  \centering
  \begin{subfigure}{0.45\linewidth}
    \includegraphics[width=\textwidth]{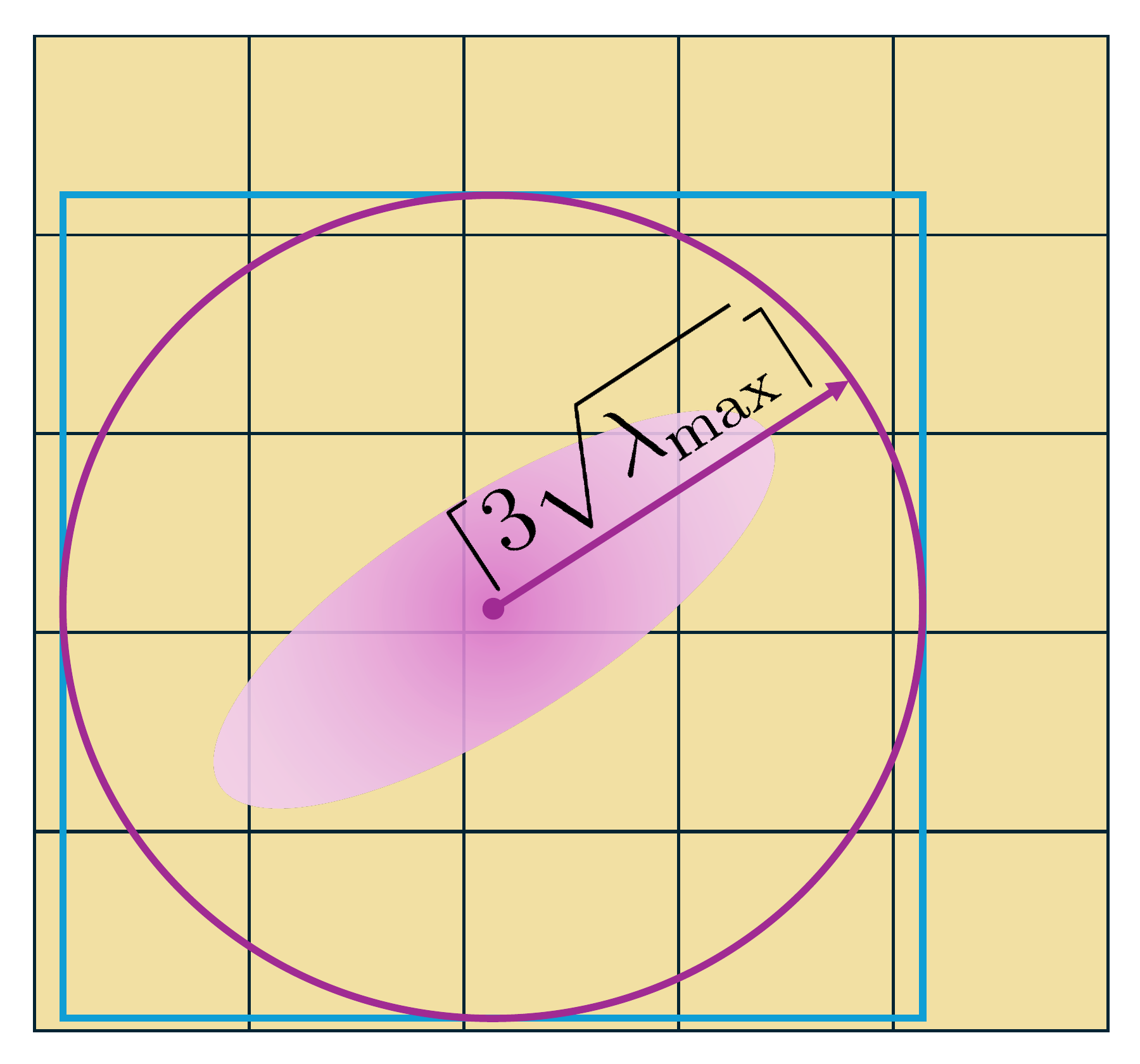}
    \caption{Original 3DGS tile intersections.}
  \end{subfigure}
  \begin{subfigure}{0.45\linewidth}
    \includegraphics[width=\textwidth]{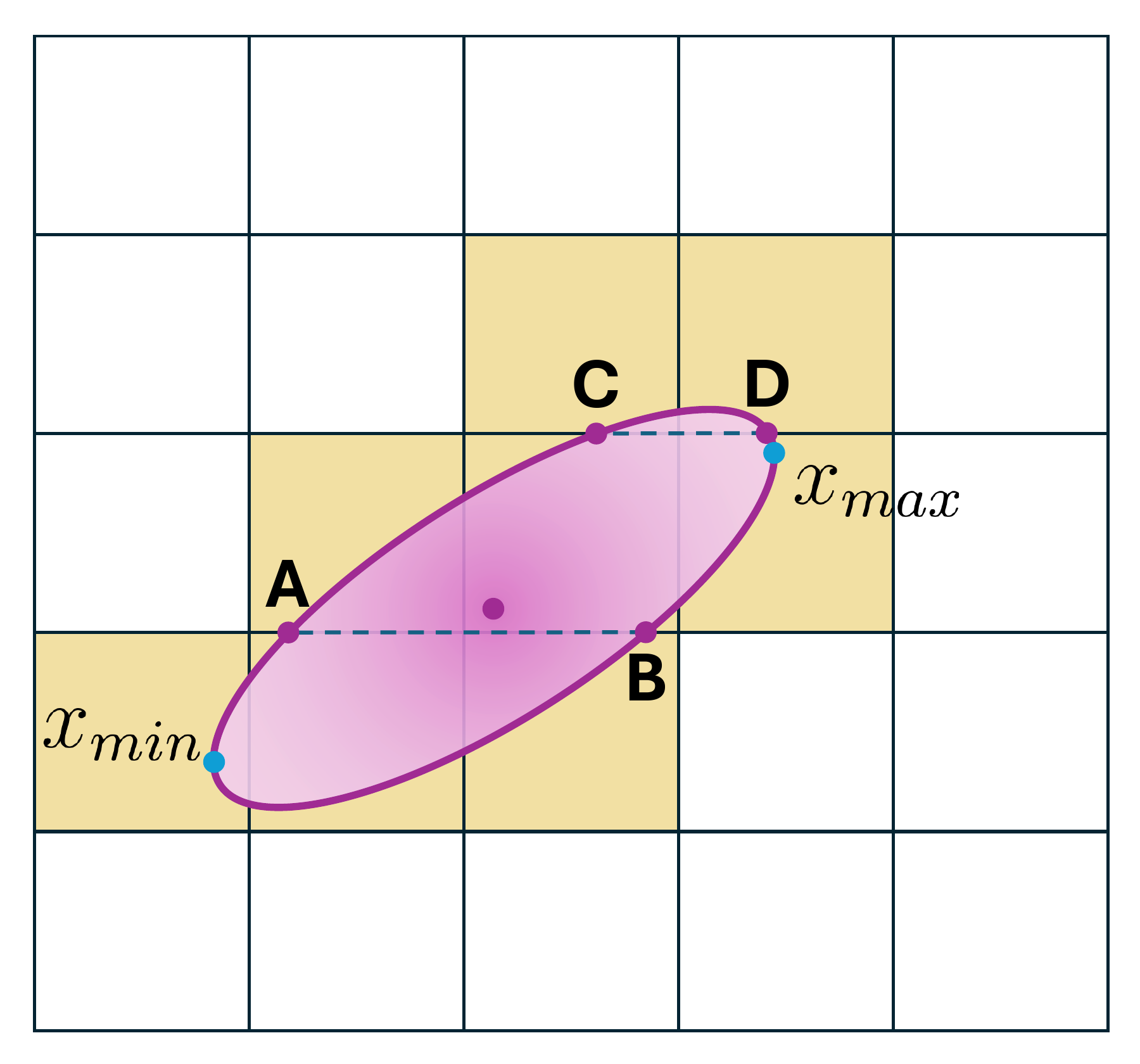}
    \caption{AccuTile tile intersections.}
  \end{subfigure}
  \caption{Conservative 3DGS circular footprints (a) versus precise projected-ellipse AccuTile intersections (b)~\cite{hanson2025speedysplatfast3dgaussian}.}

  \label{fig:accutile-comp}
\end{figure}

The \code{render} kernel, depicted in \cref{fig:pipeline-overview} sums Gaussian contributions to generate the final image. Its runtime grows linearly with the number of Gaussians per tile ($O(N)$), making effective culling crucial for performance. In the original 3DGS pipeline, \code{preprocess} uses conservative circular footprints, which overestimates tile coverage (see \cref{fig:accutile-comp}) and inflates the workload in \code{render}.

We adopt AccuTile \cite{hanson2025speedysplatfast3dgaussian} for \textbf{projected-ellipse} intersection and tighter Gaussian-tile mappings (see \cref{fig:accutile-comp}). In practice:

\begin{itemize}
  \item \code{preprocess} computes per-Gaussian tile counts via \code{accutileTouched} (Algorithm 1 in SpeedySplat).
  \item \code{duplicateWithKeys} populates the Gaussian–tile mapping using these counts.
\end{itemize}

This approach reduces the number of active tiles processed by \code{render}, directly cutting kernel runtime. Notably, while AccuTile relaxes some coalescing in \code{duplicateWithKeys}, the overall execution time drops significantly (see \cref{sec:results}). The optimisation is general and can be applied to any X-ray Gaussian forward projector following a similar pipeline.

\begin{figure*}
  \centering
  \includegraphics[width=0.75\linewidth]{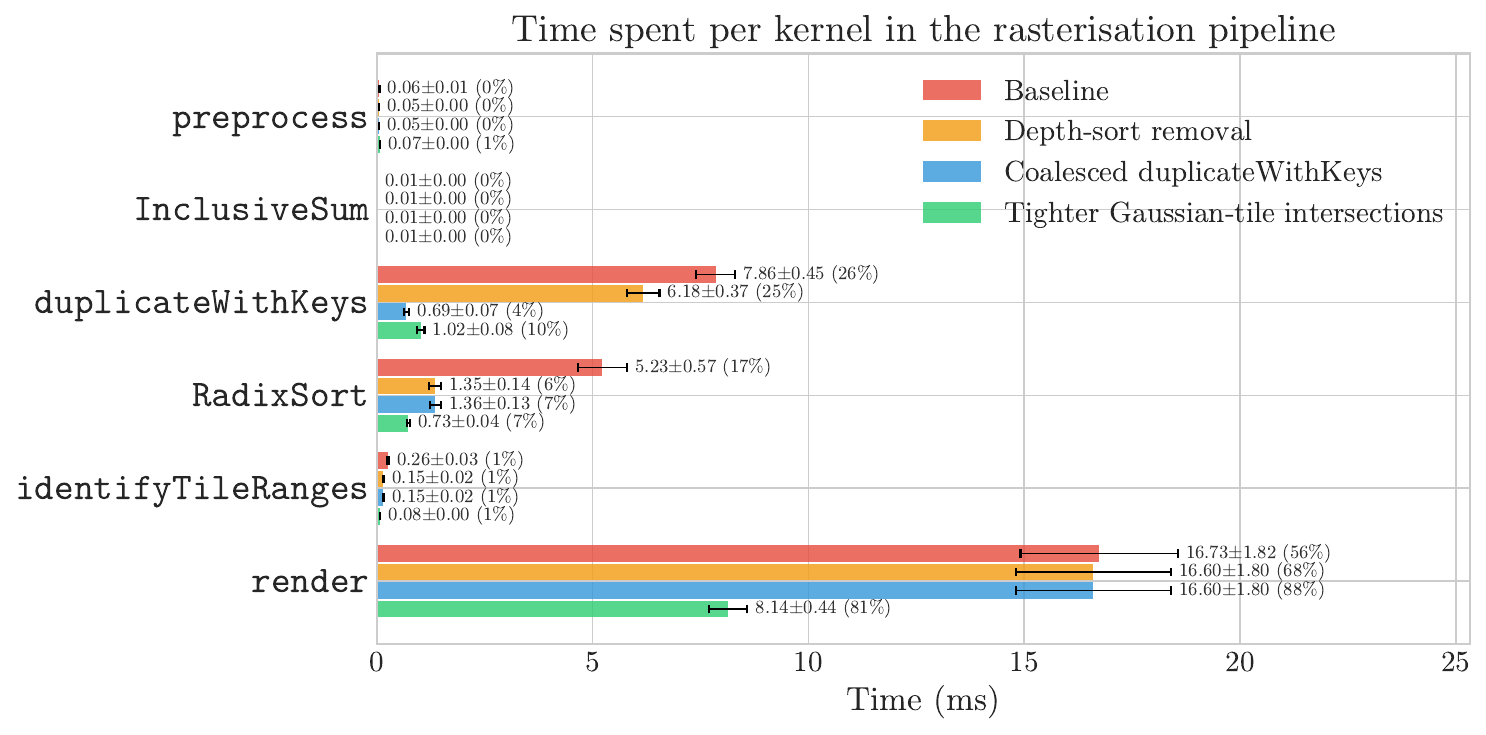}
  \caption{Kernel runtime breakdown on RTX A1000 Mobile for the Chest dataset (1024$\times$1024). Error bars show variance across viewing angles.}
  \label{fig:kernel-breakdown-iter}
\end{figure*}

\begin{table*}
  \centering
  \scriptsize
  \resizebox{\linewidth}{!}{
    \begin{tabular}{lcccc|cccc}
      \toprule
      & \multicolumn{4}{c}{Chest ($\approx$ 68k Gaussians)} & \multicolumn{4}{c}{BrainWeb ($\approx$ 150k Gaussians)} \\
      \cmidrule(lr){2-5} \cmidrule(lr){6-9}
      & \ac{fps} $\uparrow$ & \ac{psnr} (dB) $\uparrow$ & \ac{ssim} $\uparrow$ & \ac{lpips} $\downarrow$
      & \ac{fps} $\uparrow$ & \ac{psnr} (dB) $\uparrow$ & \ac{ssim} $\uparrow$ & \ac{lpips} $\downarrow$ \\
      \midrule
      Baseline (R$^{2}$-Gaussian) & 33.59 & N/A & N/A & N/A & 11.18 & N/A & N/A & N/A \\
      + Depth sort removal & 41.67 & 92.19 & 1.0000 & 0.0000 & 13.98 & 91.0550 & 1.0000 & 0.0000 \\
      + Coalesce \texttt{duplicateWithKeys} & 53.51 & 92.19 & 1.0000 & 0.0000 & 18.63 & 91.0550 & 1.0000 & 0.0000 \\
      + Better Gaussian culling$^\dagger$
      & 100.59 & 68.72 & 0.9999 & 0.0000
      & 49.94 & 70.9116 & 0.9999 & 0.0000 \\
      \bottomrule
    \end{tabular}
  }
  \par\vspace{0.4em}
  {\footnotesize $^\dagger$AccuTile culling is not combined with coalesced \code{duplicateWithKeys} in our implementation; this row applies depth-sort removal and AccuTile only.}
  \caption{Incremental evaluation on RTX A1000 Mobile (Chest and BrainWeb). \ac{fps} from forward projection; \ac{psnr}/\ac{ssim}/\ac{lpips} measure agreement with the R$^2$-Gaussian renderer on the same views ($\uparrow$ = higher is better, $\downarrow$ = lower is better).}
  \label{tab:perf}
\end{table*}

\section{Experiments}
\label{sec:experiments}

\subsection{Datasets}
\label{sec:datasets}

We evaluate our method on four datasets: \textit{Chest}, \textit{Beetle}, \textit{Mount}, and \textit{BrainWeb}. The Chest scans are from LIDC-IDRI~\cite{kwan1999mri}, while Mount and Beetle are synthetic objects obtained from SciVis~\cite{collins1998design}. BrainWeb provides simulated brain MRI volumes~\cite{brainweb, kwan1996extensible}. Chest, Mount, and Beetle use pre-trained R$^2$-Gaussian models. BrainWeb was trained with the same procedure for 30\,000 iterations.

Following the preprocessing protocol in R$^2$-Gaussian, all volumes are normalised to $[0,1]$ and resized to $256 \times 256 \times 256$. X-ray projections are generated using the TIGRE tomography toolbox~\cite{tigre}, producing $512 \times 512$ images over a full $360^\circ$ rotation. Gaussian noise (mean 0, standard deviation 10) and Poisson noise ($\lambda = 10^5$) are added to simulate realistic acquisition conditions.

\subsection{Experimental Setup}

We evaluate the proposed optimisations on X-ray Gaussian models produced with the R$^2$-Gaussian training procedure.\footnote{
  At the time of writing, X-Field could not be reproduced because the public repository is non-functional and required datasets are unavailable. We therefore adopt R$^2$-Gaussian as a reproducible baseline. All proposed optimisations are architecture-level and directly transferable to other X-ray Gaussian pipelines, including X-Field.
} The datasets Chest, Mount, and Beetle use the released checkpoints, while BrainWeb uses a model we trained with the same procedure. Every comparison keeps the trained model fixed, so measured differences come from the forward projector rather than from a change of representation.

All timing and ablation results in \cref{tab:perf} and \cref{fig:kernel-breakdown-iter} are measured on an NVIDIA RTX A1000 Mobile GPU (6 GiB VRAM, Ampere, Compute Capability 8.6). A second forward-pass profile, reported in \cref{sec:desktop-gpu}, uses an NVIDIA RTX 5090. Training times were measured in the full R$^2$-Gaussian tree with our changes applied, and the kernel profiles were measured in a forward-pass-only program. Both were run with CUDA~13. We measure forward projection performance using runtime per projection (in milliseconds) and convert it to frames per second (\ac{fps}), reporting the mean \ac{fps} across views and the \ac{fps} of the slowest view.

\ac{psnr} \cite{psnr}, \ac{ssim} \cite{Wang2004}, and \ac{lpips} \cite{zhang2018unreasonableeffectivenessdeepfeatures} compare each optimised renderer against the \textbf{R$^2$-Gaussian forward pass on the same views}, not against ground-truth projection images. Optimisations (1) and (2) discussed in Section~\ref{ssec:optimisations} are lossless in this sense: outputs match the baseline within floating-point tolerance, so \ac{ssim} $\approx 1$ and \ac{lpips} $\approx 0$ are expected. Optimisation (3) changes which Gaussians contribute to a tile and is evaluated as a forward-pass speed-accuracy tradeoff; \ac{psnr} reports the magnitude of deviation from the baseline renderer.

\section{Results}
\label{sec:results}

\cref{tab:perf} reports incremental performance. Removing depth sorting yields $\approx$1.25$\times$ higher \ac{fps} without changing renderer outputs. Coalesced \code{duplicateWithKeys} reaches 53.51 \ac{fps} (Chest) and 18.63 \ac{fps} (BrainWeb), $\approx$1.6$\times$ over baseline while remaining numerically identical to the baseline renderer.

AccuTile culling reaches 100.59 \ac{fps} (Chest) and 49.94 \ac{fps} (BrainWeb), about $3\times$ and $4.5\times$ over baseline, respectively. As in \cref{fig:kernel-breakdown-iter}, time shifts from \code{render} and sort stages toward cheaper preprocessing. \ac{psnr} drops relative to the baseline renderer; \ac{ssim} and \ac{lpips} stay near unity because they still measure agreement with that reference, not ground-truth image quality.

These results confirm that optimisations (1) and (2) are lossless forward-pass accelerations, while optimisation (3) is an optional tradeoff between speed and renderer accuracy.

\subsection{Per-scene Metrics}

\begin{figure*}
  \centering
  \includegraphics[width=\linewidth]{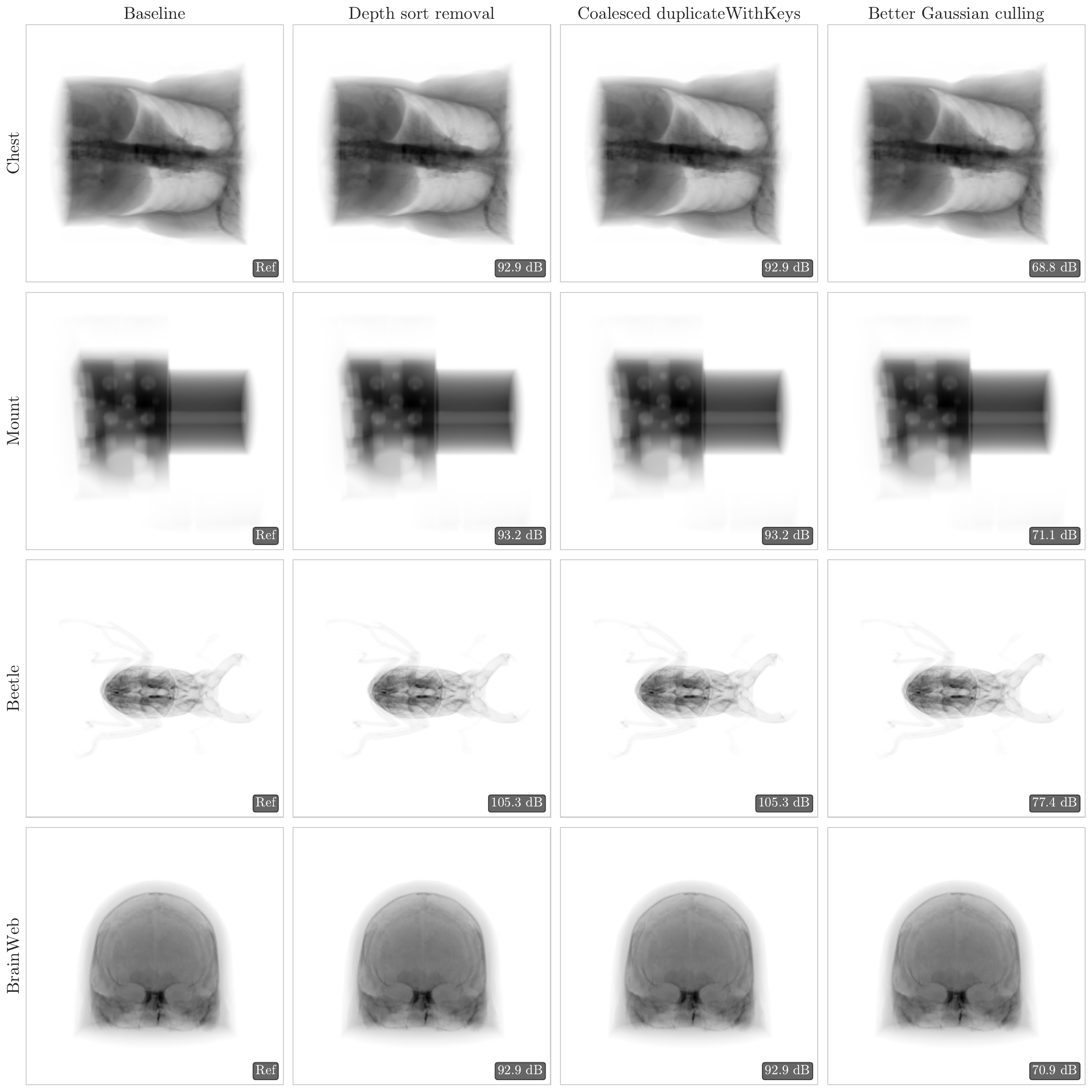}
  \caption{Example projections produced by the rasterizer for different datasets (arranged along the Y-axis) and across various optimisations (arranged along the X-axis). The corresponding \ac{psnr} $\uparrow$ is indicated at the bottom-right of each image.}
  \label{fig:comparison}
\end{figure*}

\cref{tab:perf} covers Chest and BrainWeb on the mobile GPU. \cref{tab:psnr}, \cref{tab:ssim}, \cref{tab:lpips}, and \cref{tab:fps} repeat that comparison on all four scenes: Chest ($\approx$ 68k Gaussians), Mount ($\approx$ 106k Gaussians), Beetle ($\approx$ 50k Gaussians), and BrainWeb ($\approx$ 150k Gaussians). Each row adds one optimisation on top of the rows above it. \cref{fig:comparison} shows a projection from each scene, with the \ac{psnr} of that view marked on the image.

The optimisations of depth-sort removal and coalesced \code{duplicateWithKeys} do not change the renderer. For these two optimisations, \ac{psnr} against the R$^2$-Gaussian forward pass is 92.19\,dB on Chest, 93.22\,dB on Mount, 105.30\,dB on Beetle, and 91.06\,dB on BrainWeb, with \ac{ssim} $= 1$ and \ac{lpips} $= 0$. The end-to-end speedups with the two optimisations are $1.60\times$, $1.49\times$, $1.43\times$, and $1.67\times$, respectively.

AccuTile culling is the step that trades off accuracy for speed. Throughput rises to $3.00\times$ on Chest, $2.49\times$ on Mount, $2.63\times$ on Beetle, and $4.47\times$ on BrainWeb. \ac{psnr} against the baseline renderer falls to 68.72\,dB, 72.41\,dB, 81.42\,dB, and 70.91\,dB on those scenes, respectively. \ac{ssim} stays at or above 0.9999 and \ac{lpips} stays at 0, so the projections remain close to the reference even where the \ac{psnr} records a numerical difference. Beetle is the easiest case on both axes: the baseline already runs at 181.83 \ac{fps}, and AccuTile agreement stays highest, at 81.42\,dB.

\begin{table*}[t]
  \centering
  \scriptsize
  \setlength{\tabcolsep}{3pt}
  \renewcommand{\arraystretch}{1.2}
  \begin{minipage}{0.48\textwidth}
    \centering
    \captionof{table}{\ac{psnr} (dB) $\uparrow$ on each scene after cumulatively applying each optimisation.}
    \label{tab:psnr}
    \resizebox{\linewidth}{!}{
      \begin{tabular}{l|cccc}
        \toprule
        Method & Chest & Mount & Beetle & BrainWeb \\
        \midrule
        + Depth sort removal & 92.1931 & 93.2173 & 105.3008 & 91.0550 \\
        + Coalesce \code{duplicateWithKeys} & 92.1931 & 93.2173 & 105.3008 & 91.0550 \\
        + Better Gaussian culling & 68.7185 & 72.4147 & 81.4157 & 70.9116 \\
        \bottomrule
    \end{tabular}}
  \end{minipage}
  \hfill
  \begin{minipage}{0.48\textwidth}
    \centering
    \captionof{table}{\ac{ssim} $\uparrow$ on each scene after cumulatively applying each optimisation.}
    \label{tab:ssim}
    \resizebox{\linewidth}{!}{
      \begin{tabular}{l|cccc}
        \toprule
        Method & Chest & Mount & Beetle & BrainWeb \\
        \midrule
        + Depth sort removal & 1.0000 & 1.0000 & 1.0000 & 1.0000 \\
        + Coalesce \code{duplicateWithKeys} & 1.0000 & 1.0000 & 1.0000 & 1.0000 \\
        + Better Gaussian culling & 0.9999 & 0.9999 & 1.0000 & 1.0000 \\
        \bottomrule
    \end{tabular}}
  \end{minipage}

  \vspace{0.75em}

  \begin{minipage}{0.48\textwidth}
    \centering
    \captionof{table}{\ac{lpips} $\downarrow$ on each scene after cumulatively applying each optimisation.}
    \label{tab:lpips}
    \resizebox{\linewidth}{!}{
      \begin{tabular}{l|cccc}
        \toprule
        Method & Chest & Mount & Beetle & BrainWeb \\
        \midrule
        + Depth sort removal & 0.0000 & 0.0000 & 0.0000 & 0.0000 \\
        + Coalesce \code{duplicateWithKeys} & 0.0000 & 0.0000 & 0.0000 & 0.0000 \\
        + Better Gaussian culling & 0.0000 & 0.0000 & 0.0000 & 0.0000 \\
        \bottomrule
    \end{tabular}}
  \end{minipage}
  \hfill
  \begin{minipage}{0.48\textwidth}
    \centering
    \captionof{table}{\ac{fps} $\uparrow$ on each scene after cumulatively applying each optimisation. Speed-ups $\uparrow$ relative to the baseline are in parentheses.}
    \label{tab:fps}
    \resizebox{\linewidth}{!}{
      \begin{tabular}{l|cccc}
        \toprule
        Method & Chest & Mount & Beetle & BrainWeb \\
        \midrule
        Baseline & 33.18 & 29.73 & 181.83 & 11.18 \\
        \midrule
        + Depth sort removal
        & \makecell{41.07 \\ (1.23$\times$)}
        & \makecell{37.84 \\ (1.27$\times$)}
        & \makecell{237.83 \\ (1.31$\times$)}
        & \makecell{13.98 \\ (1.25$\times$)} \\
        + Coalesce \code{duplicateWithKeys}
        & \makecell{53.03 \\ (1.60$\times$)}
        & \makecell{44.33 \\ (1.49$\times$)}
        & \makecell{259.74 \\ (1.43$\times$)}
        & \makecell{18.63 \\ (1.67$\times$)} \\
        + Better Gaussian culling
        & \makecell{99.52 \\ (3.00$\times$)}
        & \makecell{73.08 \\ (2.49$\times$)}
        & \makecell{478.51 \\ (2.63$\times$)}
        & \makecell{49.94 \\ (4.47$\times$)} \\
        \bottomrule
    \end{tabular}}
  \end{minipage}
\end{table*}

\subsection{Training Time}

Forward-pass speed is not the whole training iteration. \cref{tab:train} gives wall-clock time for 5\,000 iterations with the same cumulative schedule. The largest gain is $1.10\times$ on Beetle (1.83 to 1.67 minutes). Chest goes from 7.05 to 6.55 minutes ($1.08\times$), Mount from 8.73 to 8.32 ($1.05\times$), and BrainWeb from 12.95 to 11.90 ($1.09\times$). On Chest, coalesced \code{duplicateWithKeys} (6.70 minutes) does not improve on depth-sort removal alone (6.68 minutes). The kernel wins are real, and most of an iteration is spent elsewhere.

\begin{table*}[t]
  \centering
  \scriptsize
  \renewcommand{\arraystretch}{1.2}
  \caption{Training time $\downarrow$ in minutes on each scene after 5\,000 training iterations, with operations applied cumulatively. Speed-ups $\uparrow$ relative to the baseline are in parentheses.}
  \label{tab:train}
  \resizebox{0.65\textwidth}{!}{
    \begin{tabular}{l|cccc}
      \toprule
      Method & Chest & Mount & Beetle & BrainWeb \\
      \midrule
      Baseline & 7.05 & 8.73 & 1.83 & 12.95 \\
      \midrule
      + Depth sort removal
      & \makecell{6.68 \\ (1.06$\times$)}
      & \makecell{8.40 \\ (1.04$\times$)}
      & \makecell{1.77 \\ (1.03$\times$)}
      & \makecell{12.40 \\ (1.04$\times$)} \\
      + Coalesce \code{duplicateWithKeys}
      & \makecell{6.70 \\ (1.05$\times$)}
      & \makecell{8.33 \\ (1.05$\times$)}
      & \makecell{1.70 \\ (1.08$\times$)}
      & \makecell{12.27 \\ (1.06$\times$)} \\
      + Better Gaussian culling
      & \makecell{6.55 \\ (1.08$\times$)}
      & \makecell{8.32 \\ (1.05$\times$)}
      & \makecell{1.67 \\ (1.10$\times$)}
      & \makecell{11.90 \\ (1.09$\times$)} \\
      \bottomrule
  \end{tabular}}
\end{table*}

\subsection{Desktop GPU Results}
\label{sec:desktop-gpu}

\begin{figure*}[t]
  \centering
  \includegraphics[width=0.8\linewidth]{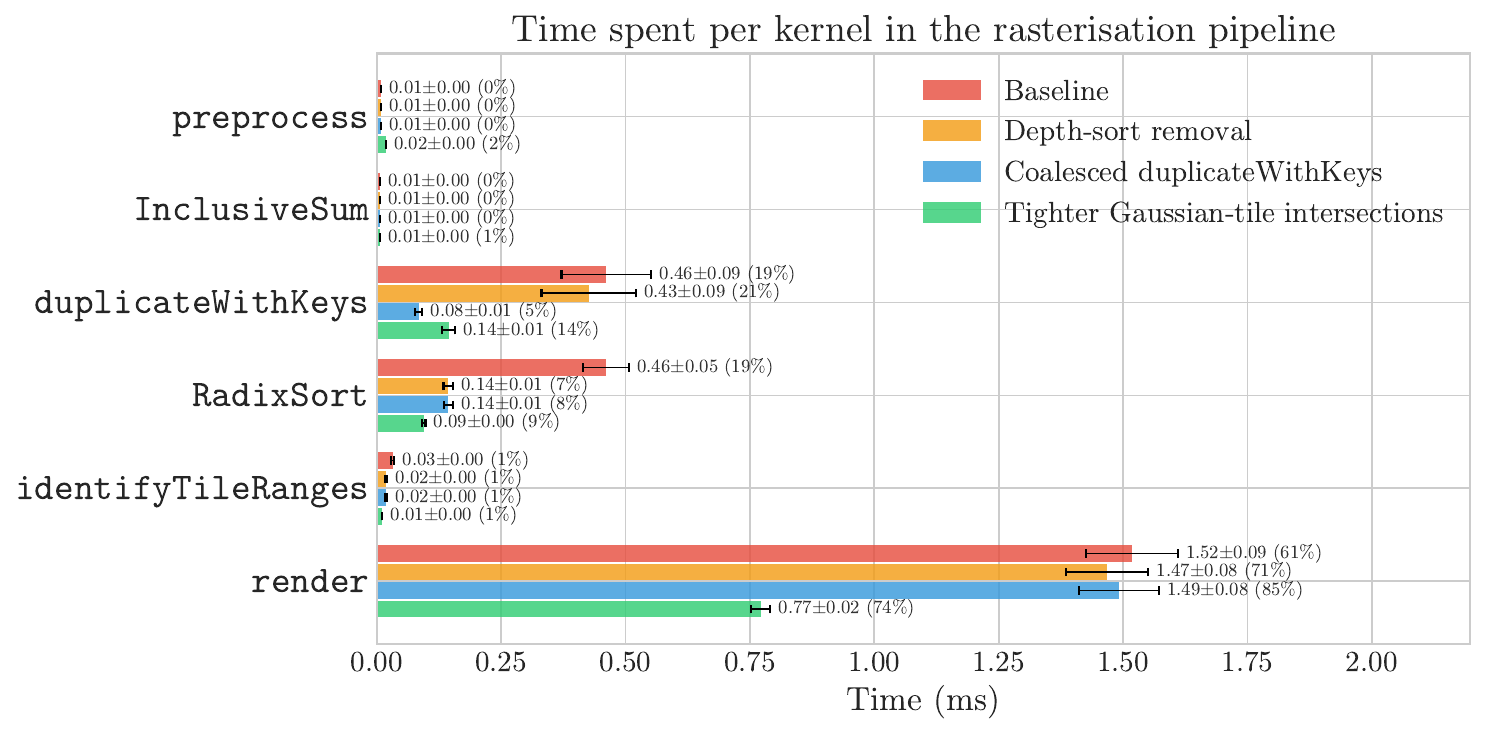}
  \caption{Per-stage kernel runtime on RTX 5090 (Chest, 1024$\times$1024). Error bars indicate variance across viewing angles.}
  \label{fig:kernel-breakdown-rtx}
\end{figure*}

\cref{fig:kernel-breakdown-rtx} breaks the Chest forward pass into per-stage kernel time on an NVIDIA RTX 5090 at $1024\times1024$, with error bars across viewing angles. \cref{tab:coalesce} is an Nsight Compute profile of \code{duplicateWithKeys} on that GPU, before and after optimisation~2. Kernel time drops from 0.49\,ms to 0.09\,ms, about $5.4\times$. Occupancy rises from 21\% to 96\%, and stores use a full 32-byte sector instead of 4 bytes. Load traffic goes the other way, from 36.2\,k sectors to 3.2\,M, because each thread finds its Gaussian by binary search over the prefix-summed tile counts. The coalesced stores outweigh that extra load.

\begin{table}[t]
  \centering
  \small
  \caption{NVIDIA Nsight Compute metrics for \code{duplicateWithKeys} (Chest, RTX 5090) before and after optimisation~2.}
  \label{tab:coalesce}
  \begin{tabular}{lcc}
    \toprule
    \textbf{Metric} & \textbf{Before} & \textbf{After} \\
    \midrule
    Kernel runtime (ms) & 0.49 & 0.09 \\
    Active threads per warp instruction & 8.02 & 31.98 \\
    Bytes used per 32-byte sector (load) & 30.12 & 4.53 \\
    Bytes used per 32-byte sector (store) & 4.00 & 32.00 \\
    Load sectors transacted & 36.2 k & 3.2 M \\
    Store sectors transacted & 10.78 M & 1.35 M \\
    Occupancy & 21\% & 96\% \\
    \bottomrule
  \end{tabular}
\end{table}

\section{Discussion}

Depth-sort removal and coalesced \code{duplicateWithKeys} provide consistent, lossless speedups relative to the inherited R$^2$-Gaussian forward pass. AccuTile integration further accelerates \code{render} at the cost of forward-pass accuracy. The optimisations generalise to X-ray pipelines that follow the preprocess $\rightarrow$ expansion $\rightarrow$ sort $\rightarrow$ render structure, including X-Gaussian, Vol3DGS, and X-Field.

A current limitation is the redundant tile counting performed in both \code{preprocess} and \code{duplicateWithKeys}. While AccuTile is used here to obtain tighter Gaussian–tile intersections, the approach is not tied to this specific method and could incorporate any alternative intersection scheme that addresses this redundancy. Future work includes applying these optimisations to X-Field and exploring tighter \emph{lossless} tile–Gaussian intersection algorithms that further reduce render workload without affecting reconstruction accuracy.

\section{Conclusion}

We present three complementary optimisations that restructure the X-ray 3DGS forward pass for efficient GPU execution without changing the attenuation model. Combined, they yield up to 3-4.5$\times$ speedup on tested hardware; the first two preserve baseline renderer outputs, while the third optional culling step trades forward-pass accuracy for additional throughput. These changes apply to existing X-ray Gaussian renderers and support interactive and training workloads that depend on fast projection.

\vspace*{-0.25cm}
\section*{Acknowledgements}
This research was performed with the support of Philips Innovation Engineering and the Eureka Xecs project TASTI (grant no. 2022005), funded by the Netherlands Enterprise Agency (RVO) and the European Union.

\bibliographystyle{IEEEtran}
\bibliography{main}
\end{document}